\documentclass[11pt,a4paper]{article}

\usepackage{memoraxpaper}
\usepackage{algorithm}
\usepackage{algorithmic}
\usepackage{longtable}
\usepackage{multirow}
\usepackage{subfiles}
\usepackage[
  backend=biber,
  style=authoryear-comp,
  maxcitenames=2,
  maxbibnames=12,
  uniquename=init,
  giveninits=true,
  doi=true,
  url=true,
  isbn=false,
  eprint=true
]{biblatex}
\ifcsname ver@authoryear-comp.cbx\endcsname
\ifdefined\DeclareCitePunctuationPosition
  \DeclareCitePunctuationPosition{\cite}{r}
  \expandafter\DeclareCitePunctuationPosition\csname cite*\endcsname{r}
\fi
\DeclareFieldFormat{prenote}{\textcolor{MemoraXBlue}{#1}\isdot}
\AtEveryCite{%
  \let\MemoraXParens\mkbibparens
  \renewcommand*{\mkbibparens}[1]{\textcolor{MemoraXBlue}{\MemoraXParens{#1}}}}
\AtEveryCitekey{\color{MemoraXBlue}}
\DeclareNameWrapperFormat{labelname}{\ifcitation{\bibhyperref{#1}}{#1}}
\fi

\DeclareFieldFormat[software]{version}{\texttt{#1}}
\DeclareFieldFormat[software]{url}{\href{#1}{Repository}}
\DeclareFieldFormat[inproceedings]{url}{\href{#1}{Proceedings}}
\AtBeginBibliography{\raggedright\sloppy}

\makeatletter
\newif\ifreportcitations
\reportcitationsfalse
\let\report@citation\citation
\def\citation#1{\global\reportcitationstrue\report@citation{#1}}
\makeatother

\newcommand{\modelfullname}{MemoraX-Text-Writer-1.0}
\newcommand{\modelname}{MemoraX W1}
\newcommand{\evaluationframeworkname}{EvalFramework}
\newcommand{\harnessname}{MemoryHarness Lite}
\newcommand{\memorysystemname}{MemorySystem}
\newcommand{\benchmarkname}{MemoraX-MemBench}
\newcommand{\sftmodelname}{SFT model}
\newcommand{\qualitymodelname}{MemoraX-Text-Writer-1.0-Quality}
\newcommand{\efficientmodelname}{MemoraX-Text-Writer-1.0-Efficient}
\newcommand{\sftwritername}{\sftmodelname{}}
\newcommand{\qwennineb}{Qwen3.5-9B}
\newcommand{\dsvflash}{DeepSeek-V4.1-Flash-1017}
\newcommand{\gptsixone}{GPT-6.1 Sol}

\reporttitle{Learning What to Remember: Dedicated Memory Writers for Long-Term AI Agents}
\reportsubtitle{\texorpdfstring{\vspace{-1.1mm}\modelfullname{} (\modelname{})}{\modelfullname{} (\modelname{})}}
\reportrunningtitle{Dedicated Memory Writers for Long-Term AI Agents}
\reportauthors{MemoraX AI Team}
\reportaffiliations{}
\reportversion{\vspace{0.2mm}Technical Report}
\reportrunningversion{Technical Report}
\reportdate{December 2026}
\reportcontact{%
  \begin{tabular}{@{}c@{\hspace{6pt}}l@{}}
    \raisebox{-0.20\height}{\includegraphics[height=9pt]{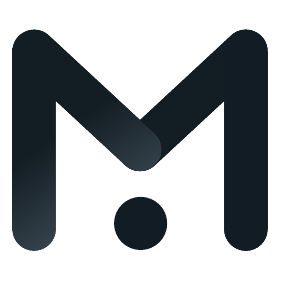}} &
      \href{https://www.memoraxai.com/}{\nolinkurl{https://www.memoraxai.com/}} \\[4pt]
    \raisebox{-0.20\height}{\includegraphics[height=9pt]{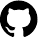}} &
      \href{https://github.com/memorax-ai}{\nolinkurl{https://github.com/memorax-ai}} \\[4pt]
    \raisebox{-0.20\height}{\includegraphics[height=9pt]{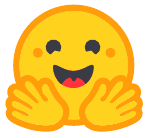}} &
      \href{https://huggingface.co/memoraxai}{\nolinkurl{https://huggingface.co/memoraxai}} 
  \end{tabular}%
}
\reportfooter{MemoraX AI Research · \modelname{}}

\reportsubject{MemoraX technical report on dedicated long-term memory writing and controlled evaluation}

\begin{document}

\makememoraxpapertitle

\enlargethispage{2\baselineskip}
\begin{reportabstract}
\addfontfeatures{Ligatures=TeX}
Long-term memory systems depend on memory writers to extract and organize important information from interaction history, yet a general-purpose LLM guided by prompts alone struggles to simultaneously control information completeness, structural consistency, and output cost. We present \modelfullname{} (\modelname{}), a family of dedicated memory-writing models built on \qwennineb{}, together with the \evaluationframeworkname{} end-to-end evaluation framework and the \benchmarkname{} private benchmark spanning multiple sources and capability families. Our models use a unified five-field protocol to produce structured, traceable memories. We complement this protocol with a content-driven multi-route data pipeline that provides supervision for a two-stage training procedure. Supervised fine-tuning first produces an \sftmodelname{}, followed by two sequential reinforcement learning phases that use the same reward formulation combining downstream answer quality with an output-length penalty. The first phase starts from the SFT checkpoint and places greater emphasis on answer quality to obtain Quality Writer; the second continues from Quality Writer and places greater emphasis on output-length control to obtain Efficient Writer. On the three internal monitoring sets, the Efficient Writer reduces the total number of serialized memory tokens across valid outputs by 52.1\% relative to Quality Writer, while mean offline QA across the three sets decreases by 3.13 points, demonstrating a controllable trade-off between writing quality and output cost. During evaluation, we hold downstream components such as the answer model and judge fixed, and assess system-level performance on the private benchmark and eight public benchmarks. Across private and public evaluations, the highest score in each setting is achieved by a \memorysystemname{} instance using either Quality Writer or Efficient Writer. Finally, we explore quality--efficiency unification and find that directional preference optimization followed by dual-teacher offline distillation effectively enables a single dense model to switch between Quality and Efficient modes through a system prompt, providing a separate offline research direction for future deployment integration.
\end{reportabstract}

\clearpage

\begin{figure}[H]
  \centering
  \includegraphics[width=0.90\linewidth]{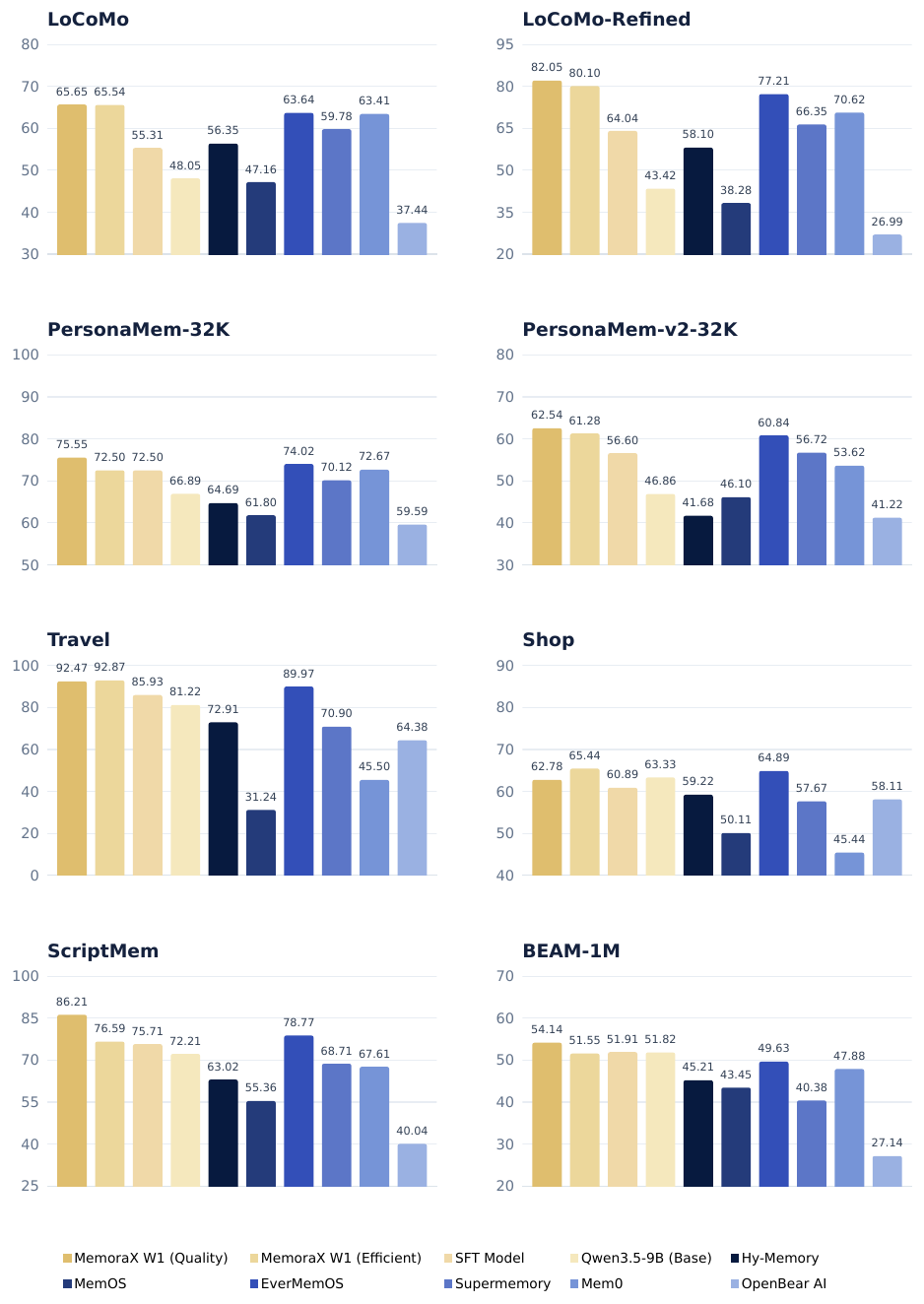}
  \caption{End-to-end results on eight public benchmarks. MemoraX W1 (Quality), MemoraX W1 (Efficient), and the \sftwritername{} denote three \memorysystemname{} instances using Quality Writer, Efficient Writer, and the supervised fine-tuning checkpoint, respectively; \qwennineb{} is the untrained base model on the same \harnessname{}. Across these benchmarks, the highest score in each is achieved by either our Quality or Efficient model: Quality Writer leads on six, while Efficient Writer leads on Travel and Shop. Compare bar heights only within the same benchmark. Bar colors identify systems.}
  \label{fig:eval_barchart_public}
\end{figure}
\clearpage

\begingroup
\pagestyle{empty}
\makeatletter
\@starttoc{toc}
\makeatother
\newpage
\endgroup
\pagestyle{memoraxpaper}

\section{Introduction}
\label{sec:introduction}

Large language models (LLMs) operating over extended dialogues and ongoing tasks must draw on information outside their immediate context window. A memory-enabled assistant typically comprises a memory system and an answer model. Within the memory system, a writer converts interactions into persistent memories, and a retriever selects evidence relevant to a later query; the answer model responds using that evidence~\parencite{mem0_2025,memos_2025,hymemory_2026}. This division allows user information, task states, and past events to remain available beyond a limited context, while making writer quality fundamental to everything that follows.

However, the writer's role goes beyond producing a fluent summary. It must determine which information deserves long-term retention while preserving associations between facts and their respective subjects, contexts, and supporting evidence. Equally important, it must represent time, conditions, and state changes accurately. If important information is omitted, downstream components cannot reliably recover what was never stored; conversely, retaining everything indiscriminately increases storage, retrieval interference, and input cost. Therefore, memory writing requires information selection and structured representation under a long-horizon downstream objective, rather than simple text compression or reformatting.

This perspective exposes two challenges. First, placing a general-purpose model behind a task prompt does not automatically produce a reliable writing policy: the model must learn both what constitutes high-quality retention and how to adjust the trade-off between writing quality and output cost for different service requirements. Second, writer performance is observed through a complete system pipeline, so changes in retrieval, answering, or judging can obscure the contribution of the writer itself. Training and evaluating a dedicated writer therefore requires jointly considering model optimization, efficiency control, and controlled evaluation. These challenges lead to the central research question of this report:

\begin{reportnote}[Research question:]
\itshape
How can we train a dedicated memory writer that provides controllable quality--efficiency operating points while preserving downstream utility, and evaluate it reliably with downstream components held fixed?
\end{reportnote}

To answer this question, we develop dedicated memory-writing models and an associated evaluation framework. Built on \qwennineb{}, \modelname{} produces structured memories through a unified five-field protocol. We also introduce a content-driven multi-route data construction pipeline that provides supervision for two sequential training stages. The first stage uses supervised fine-tuning (SFT) to establish reliable structured writing. The quality-oriented \textbf{Quality Writer} (\qualitymodelname{}) is initialized from the resulting SFT checkpoint and trained using Group Relative Policy Optimization (GRPO). The efficiency-oriented \textbf{Efficient Writer} (\efficientmodelname{}) is then initialized from the Quality Writer checkpoint and further trained using GRPO. Both RL phases use the same reward formulation combining downstream question answering (QA) scores with an output-length penalty, but the quality-oriented phase places greater relative weight on downstream QA, whereas the efficiency-oriented phase places greater emphasis on the output-length penalty. We use these short names throughout the remainder of this report. The two models provide distinct quality and efficiency operating points rather than two inference modes of a single checkpoint.

On the evaluation side, we introduce \evaluationframeworkname{}, an end-to-end evaluation framework that connects memory writing, evidence retrieval, answer generation, and judging while holding downstream components such as the answer model and judge fixed for writer comparisons. Building on this framework, we further construct \benchmarkname{}, a private development benchmark covering 31 sources and 7 capability families, and use it for model development and selection; public evaluation was conducted after model selection. Public evaluation covers eight benchmarks, including LoCoMo~\parencite{locomo_2024}, LoCoMo-Refined~\parencite{locomo_refined_2026}, PersonaMem-32K~\parencite{personamem_2025}, and PersonaMem-v2-32K~\parencite{personamem_v2_2025}, with LoCoMo and its refined version counted separately. Across private and public evaluations, the highest score in each setting is achieved by a \memorysystemname{} instance using either Quality Writer or Efficient Writer. We report task-specific metrics separately rather than combining heterogeneous results into a single aggregate score.

Beyond the two standalone writers, we investigate quality--efficiency unification within a single dense model. A two-stage approach combining directional Direct Preference Optimization (DPO) with dual-teacher offline distillation is effective in our offline evaluation: the first stage establishes a distinction between modes, while the second learns the two writing behaviors, enabling the model to switch between Quality and Efficient modes through a system prompt. We report these findings as internal offline exploration, separately from the main two-model training and end-to-end evaluation results.

Our contributions are summarized as follows:
\begin{itemize}[nosep]
  \item \textbf{Dedicated memory writers.} We introduce \modelname{} and a structured five-field memory-writing protocol, and train Quality Writer and Efficient Writer to support quality-oriented and efficiency-oriented long-term memory writing, respectively.
  \item \textbf{Data pipeline and two-stage training.} We construct a content-driven multi-route data pipeline and a two-stage training procedure that combines supervised fine-tuning with two sequential GRPO phases, producing quality-oriented and efficiency-oriented operating points.
  \item \textbf{Controlled evaluation and private benchmark.} We develop \evaluationframeworkname{} for system-level writer comparisons under fixed downstream components and construct \benchmarkname{}, a private development benchmark covering 31 sources and 7 capability families, for model development and selection. We evaluate the selected models on eight public benchmarks after model selection.
  \item \textbf{Quality--efficiency unification.} We show in offline evaluation that directional DPO followed by dual-teacher offline distillation enables prompt-based switching between Quality and Efficient modes in a single model, providing a separate direction for future deployment integration.
\end{itemize}

The remainder of this report first reviews related work and defines the writing task and system. It then describes the data construction pipeline and two-stage training methodology, followed by private and public evaluation. Moreover, a dedicated chapter examines quality--efficiency unification. The report concludes by discussing the boundaries of the current work and directions for future research.

\ifSubfilesClassLoaded{
  \ifreportcitations
    \printbibliography
  \fi
}{}

\end{document}

\section{Background and Related Work}
\label{sec:background}

This chapter reviews prior work on memory systems and write paths, trainable memory writing and management, and long-term memory evaluation. We first examine how existing systems organize persistent records, then compare different training objectives for memory writing, and finally summarize benchmark designs and controlled evaluation principles relevant to our writer.

\subsection{Memory Systems and Write Paths}

The ability to convert interaction experiences into persistent, reusable records distinguishes long-term memory systems from approaches that rely on a single context window. Generative Agents store experiences, form reflections, and dynamically retrieve relevant records to support subsequent planning~\parencite{generative_agents_2023}. MemoryBank introduces memory updating, reinforcement, and forgetting for long-term companionship~\parencite{memorybank_2024}. These early studies show that persistent memory requires not only preserving history but also continually determining how information is retained and organized.

Existing systems have developed diverse designs for memory organization. MemGPT, MemoryOS, and MemOS respectively employ virtual context management, tiered short-, mid-, and long-term storage, and unified resource scheduling, with an emphasis on memory capacity and hierarchy~\parencite{memgpt_2023,memoryos_2025,memos_2025}. A-MEM uses dynamic indexing and linking to form an evolving memory network, while Zep maintains dynamic facts and their historical relationships with a temporally aware knowledge graph; both place greater emphasis on associations between records~\parencite{amem_2025,zep_2025}. Mem0 maintains persistent memory through incremental extraction and management, whereas EverMemOS organizes the memory lifecycle through episodic trace formation, semantic consolidation, and reconstructive recollection~\parencite{mem0_2025,evermemos_2026}. These differences show that writing does more than produce textual records: it also determines how records enter the organizational and control processes of a memory system.

Rather than redefining a complete memory operating system, we abstract its relatively independent writing responsibility into a dedicated writer task: converting the current input into structured, retrievable memory records. This separation allows writing quality to be analyzed independently of specific storage structures and reading policies. It also supports comparisons of different writer models with downstream components held fixed, preventing system architecture differences from being conflated with gains from model training.

\subsection{Trainable Memory Writing and Management}

Once the writer's independent role has been defined, a natural question is how to optimize its writing behavior through training. Existing work differs markedly in what is trained. Memory-R1 uses outcome-driven reinforcement learning to fine-tune a Memory Manager for structured ADD, UPDATE, DELETE, and NOOP operations and an Answer Agent for selecting and reasoning over relevant entries~\parencite{memoryr1_2025}. Mem-alpha uses downstream QA feedback over complete interaction histories to optimize memory construction~\parencite{memalpha_2025}. MemAgent addresses ultra-long texts by learning a recurrent memory mechanism through segmented reading and overwrite-based updates~\parencite{memagent_2025}. These routes respectively target external memory operations, memory construction, and model-native compression. Consequently, downstream QA scores alone cannot isolate the contribution of the writing component in each approach.

Long-term memory systems also face a credit-assignment problem: an early write may not demonstrate its value until a later question, and the final answer score cannot directly reveal the contribution of each individual write. Prior work addresses this issue through process-level attribution and component-separated evaluation with reading and scoring components held fixed~\parencite{memt_2026,hymemory_2026,longmemeval_2025}. Building on this broader principle of responsibility separation, we first train the \sftmodelname{}. Both RL phases use GRPO with the same reward formulation, combining downstream QA performance and an output-length penalty. Quality Writer is initialized from the resulting SFT checkpoint and trained with greater relative weight on downstream QA, whereas Efficient Writer is subsequently initialized from the Quality Writer checkpoint and trained with greater emphasis on the output-length penalty. In this report, gains attributed to writer training exclude improvements resulting from jointly training the answer model, learning the full set of memory-management operations, or optimizing the retrieval policy.

\subsection{Long-Term Memory Evaluation}

The effectiveness of a training strategy must be verified on held-out evaluation data that are independent of the training data, and different evaluation tasks emphasize different memory capabilities. Long-term memory evaluation therefore first asks what a system has retained. LoCoMo evaluates conversational memory through single-hop, multi-hop, and temporal questions over long conversations~\parencite{locomo_2024}. LongMemEval further distinguishes information extraction, multi-session reasoning, knowledge updates, and abstention~\parencite{longmemeval_2025}. PersonaMem and its subsequent version focus on dynamic user profiles and implicit persona information, respectively~\parencite{personamem_2025,personamem_v2_2025}, while BEAM extends evaluation to longer conversational and document contexts~\parencite{beam_2026}. Together, these tasks show that writer quality must be verified through subsequent retrieval and answering, rather than judged solely from the surface form of generated text.

Another line of work examines how to diagnose memory failures and improve scoring reliability. LoCoMo-Refined audits questions and applies stricter judge constraints on temporal granularity, required information, and unsupported additions; its results are not interchangeable with those obtained under the original LoCoMo protocol~\parencite{locomo_refined_2026}. ScriptMem constructs diagnostic questions from characters, events, and relations in scripted narratives to distinguish different memory failure modes~\parencite{scriptmem_2026}. MemoryArena further evaluates whether memory supports subsequent actions, assessing the practical value of earlier experience in multi-session environments with interdependent tasks, including the Travel and Shop tasks used in our evaluation~\parencite{memoryarena_2026}. This section summarizes only the task focus of each benchmark. In our proposed \evaluationframeworkname{}, we hold downstream components fixed when comparing memory systems and report each public task's metric separately
under a unified evaluation setup, rather than aggregating heterogeneous results into an overall ranking without a clearly defined scope. Detailed configurations and experimental results are presented in \ifSubfilesClassLoaded{the Evaluation chapter}{Section~\ref{sec:evaluation}}.

\ifSubfilesClassLoaded{
  \ifreportcitations
    \printbibliography
  \fi
}{}

\end{document}

\section{Task Formulation and System Overview}
\label{sec:overview}

This chapter defines the memory-writing task and the responsibilities of a dedicated writer. It then introduces the five-field memory schema and add-only write protocol, followed by the system components and controlled evaluation framework used to compare writers.

\subsection{Task Definition and Model Role}
\label{sec:task_definition}

Memory writing identifies information worth retaining from ongoing conversations and documents and converts it into structured, retrievable records. The goal is not only to produce a fluent summary but also to determine which information should be stored in long-term memory and how to represent it so that it remains useful in future interactions.

This task arises from practical needs in long-term interactions. A single context window can accommodate part of the interaction history, but as conversations span longer periods and documents grow, important information gradually falls outside the model's visible context. Simply concatenating the full history increases input cost and does not guarantee that the model can locate genuinely relevant information.

\modelname{} is the dedicated model responsible for this writing task. Built on \qwennineb{}, it learns to extract and organize long-term memories. Its core responsibilities are to identify information worth preserving, maintain associations between memories and their subjects and contexts, and output these records in a unified structure. Compared with prompting a general-purpose LLM alone, dedicated training places greater emphasis on persistence, traceability, and downstream utility.

The writer operates within a complete memory system, and its records must remain retrievable and useful for downstream answers~\parencite{mem0_2025,hymemory_2026}. It must balance two competing failure modes. If important information is omitted, subsequent components cannot reliably recover information that never entered the memory bank. Conversely, indiscriminately retaining everything increases retrieval interference, storage requirements, and input cost, making relevant evidence harder to use. The objective is therefore to retain important information while limiting low-value writes, rather than to maximize the number of extracted records. This task definition also determines how \modelname{} should be evaluated: its outputs must be validated through the complete memory pipeline rather than by comparing the surface form of generated text alone. Building on this formulation, we next describe the memory schema and write protocol before turning to data construction and the model's performance in \evaluationframeworkname{}.

\subsection{Memory Schema and Write Protocol}
\label{sec:memory_schema}

Memory writing requires not only identifying information worth retaining but also representing it in a consistent structure. Free-form text can obscure subjects, relations, and provenance, making records difficult to retrieve and interpret reliably. \modelname{} therefore organizes each memory with five fields: \texttt{bucket\_type}, \texttt{subject\_key}, \texttt{predicate\_key}, \texttt{text}, and \texttt{source\_ids}.

\begin{itemize}[nosep]
  \item \textbf{\texttt{bucket\_type}}: Specifies the semantic category of a memory and supports organized storage.
  \item \textbf{\texttt{subject\_key}}: Identifies the entity associated with a memory, reducing the risk of misattributing attributes, plans, or states across entities.
  \item \textbf{\texttt{predicate\_key}}: Encodes the relation between a subject and an attribute or event, supporting consistent representations of preferences, plans, current states, and other relations.
  \item \textbf{\texttt{text}}: Contains the self-contained factual statement and preserves necessary conditions, temporal information, and state rather than reducing the record to a context-free conclusion.
  \item \textbf{\texttt{source\_ids}}: Links the memory to its original evidence for traceability and verification.
\end{itemize}

Collectively, these fields define a structured writing protocol that explicitly encodes semantic category, subject relation, factual content, and provenance, supporting organized storage and downstream use without reducing each memory to unconstrained free-form text. Two illustrative examples created for this report are provided in \ifSubfilesClassLoaded{the appendix}{Appendix~\ref{app:memory_examples}}.

Beyond specifying the structure of each memory, the writing protocol also defines how new records are added to the memory bank. Within the automatic write path, add-only refers only to the operations emitted by the writer: it generates new \texttt{memories} and does not issue overwrite or delete operations. In our training setup, the contextual evidence consists of \texttt{history\_turns} and \texttt{current\_turn}; no existing memories are supplied to the writer. Here, \texttt{current\_turn} denotes the current interaction or source segment being processed, while \texttt{history\_turns} contains optional preceding context and may be empty for first-window or single-chunk inputs. History provides context for reference resolution and for interpreting confirmations or corrections in the current turn, while \texttt{current\_turn} is the sole source of evidence for new facts. Information that appears only in history and is not re-expressed, confirmed, or changed in the current turn is not emitted. An explicit correction or state change produces a new record representing the current increment. Thus, add-only in our setup does not imply that the writer reads existing memories, deduplicates against the memory bank, or maintains memory versions. This scoped output convention is similar to the ADD-only semantics of the current V3 automatic write path in Mem0~\parencite{mem0_v3_migration_2026}, although it does not preclude explicit update or deletion interfaces elsewhere in the system.

The same input assembly, field definitions, and writing protocol are maintained across training and inference. This consistency avoids output-format mismatches between training and deployment and aligns data construction, model training, and downstream evaluation around a common writing objective.

\subsection{\evaluationframeworkname{} and Controlled Evaluation}
\label{sec:evaluation_harness}

Table~\ref{tab:system_naming} summarizes the unified names and roles of the models, evaluation framework, system components, and private benchmark used throughout this report.

\begin{table}[H]
  \centering
  \caption{Unified names and responsibilities of the models, evaluation framework, system components, and private benchmark.}
  \label{tab:system_naming}
  \begin{tabularx}{\linewidth}{@{}p{0.16\linewidth}p{0.29\linewidth}X@{}}
    \toprule
    \textbf{Object} & \textbf{Unified name} & \textbf{Responsibility} \\
    \midrule
    Writer & \modelname{}; \textbf{Quality Writer} and \textbf{Efficient Writer} & Dedicated memory-writing model family that converts raw conversations or documents into structured memories. The two short names denote independent checkpoints. \\
    Private\newline benchmark & \benchmarkname{} & Private development benchmark covering 31 sources and 7 capability families, used for model development and selection. \\
    Evaluation framework & \evaluationframeworkname{} & Complete evaluation shell connecting memory writing, evidence retrieval, answer generation, and judging. \\
    Evaluated\newline memory system & \memorysystemname{} & Combines the writer with \harnessname{} for end-to-end evaluation. \\
    Memory\newline harness & \harnessname{} & Provides the \texttt{Add} workflow, persistent storage, and \texttt{Search} retrieval. \\
    \bottomrule
  \end{tabularx}
\end{table}

To keep writer evaluation independent of production-system engineering, we use \harnessname{}, a lightweight \texttt{Add}/\texttt{Search} harness rather than the full production MemoraX system. The writer is trained independently of the production system.

Using these components, \evaluationframeworkname{} executes the four-stage evaluation pipeline. The writer first converts raw conversations or documents into structured memories. Given a query, the retriever then selects relevant evidence from the resulting memory bank, after which the answer model generates a response from that evidence. Finally, the judge evaluates the response against reference answers and grading rules, assessing correctness, completeness, and compliance with the grading requirements. For controlled writer comparisons, the \harnessname{} configuration, answer model, and judge remain fixed, making memory-writing outputs the principal comparison factor while reducing confounding from retrieval, answer generation, and scoring.

The resulting score is therefore a system-level measure. Score computation and experimental results are presented in \ifSubfilesClassLoaded{the Evaluation chapter}{Section~\ref{sec:evaluation}}.

\ifSubfilesClassLoaded{
  \ifreportcitations
    \printbibliography
  \fi
}{}

\end{document}

\section{Data Construction}
\label{sec:data}
\begin{figure}[!t]
  \centering
  \includegraphics[
    width=\linewidth
  ]{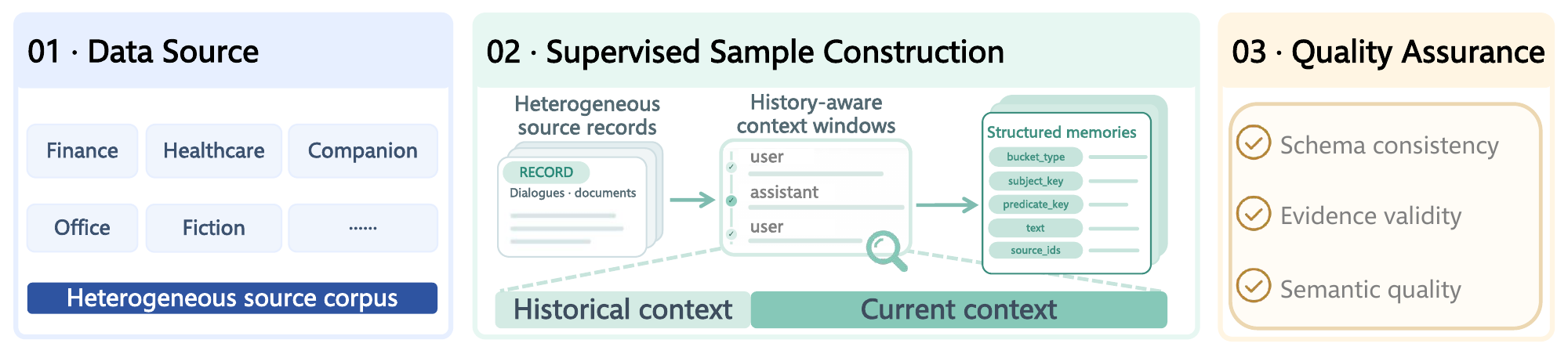}
  \caption{Overview of the SFT data construction for \modelname{}. The figure summarizes source materials, the organization of heterogeneous records into history-aware context windows and structured memory targets, and quality checks for schema consistency, evidence validity, and semantic quality.}
  \label{fig:data_construction_pipeline}
\end{figure}

We construct supervised data to train \modelname{}, as illustrated in Figure~\ref{fig:data_construction_pipeline}. The remainder of this section describes the source materials and their coverage, how they are organized into SFT samples, and quality checks conducted on the resulting dataset.

\subsection{Data Sources}
\label{sec:data_sources}

We assemble a corpus spanning several scenarios, including finance, healthcare, companion interactions, office tasks, and fiction. The corpus includes multi-turn dialogues, task-oriented records, domain documents, and narratives. Together, these materials cover complementary memory demands, including the retention of persistent facts, personal preferences, and decisions, as well as the tracking of evolving states across interactions. This coverage supports learning to extract relevant information, resolve references, and preserve entity attribution and temporal context in long-term memory writing.

\subsection{Supervised Sample Construction}
\label{sec:annotation_sample_construction}
With the source corpus in place, we next transform it into history-aware context windows through three stages: standardization, screening, and segmentation. Specifically, source-specific adapters standardize heterogeneous materials into ordered message sequences, and screening retains interactions and documents suitable for long-term memory annotation. We then segment the retained records and organize them into windows that pair new content with relevant history.

\paragraph{Context Construction.}
We first standardize heterogeneous source materials into an ordered representation and screen them for relevance to long-term memory writing. We then divide the retained interactions and documents into sequential segments along natural boundaries, preserving the coherence of the source material. Each context window consists of the current segment and a portion of its preceding context from the same source, providing the context needed to interpret the current segment.
\paragraph{Supervision Targets.}
For each context window, we identify information worth retaining and express it as a structured memory target. Each supervised sample pairs the contextualized source content with a target following the five-field schema defined in \ifSubfilesClassLoaded{the Memory Schema section}{Section~\ref{sec:memory_schema}}. Targets are grounded in the source content and preserve relevant entity attribution and temporal context. When a window contains no information worth retaining, an empty target is included to teach the model when to refrain from writing a memory.

\subsection{Quality Assurance}
\label{sec:data_composition_qc}
The final SFT dataset combines samples from diverse sources to cover stable fact retention and dynamic state tracking. Furthermore, we checked the constructed SFT dataset for structural consistency, evidence validity, factual accuracy, and redundancy. The checks considered whether annotations followed the required five-field schema, whether the cited evidence supported the associated memory content, whether the content accurately reflected the source material, and whether it contained redundant information.

\ifSubfilesClassLoaded{
  \ifreportcitations
    \printbibliography
  \fi
}{}

\end{document}

\section{Training Methodology}
\label{sec:training}

\begin{figure}[!t]
  \centering
  \includegraphics[width=\textwidth]{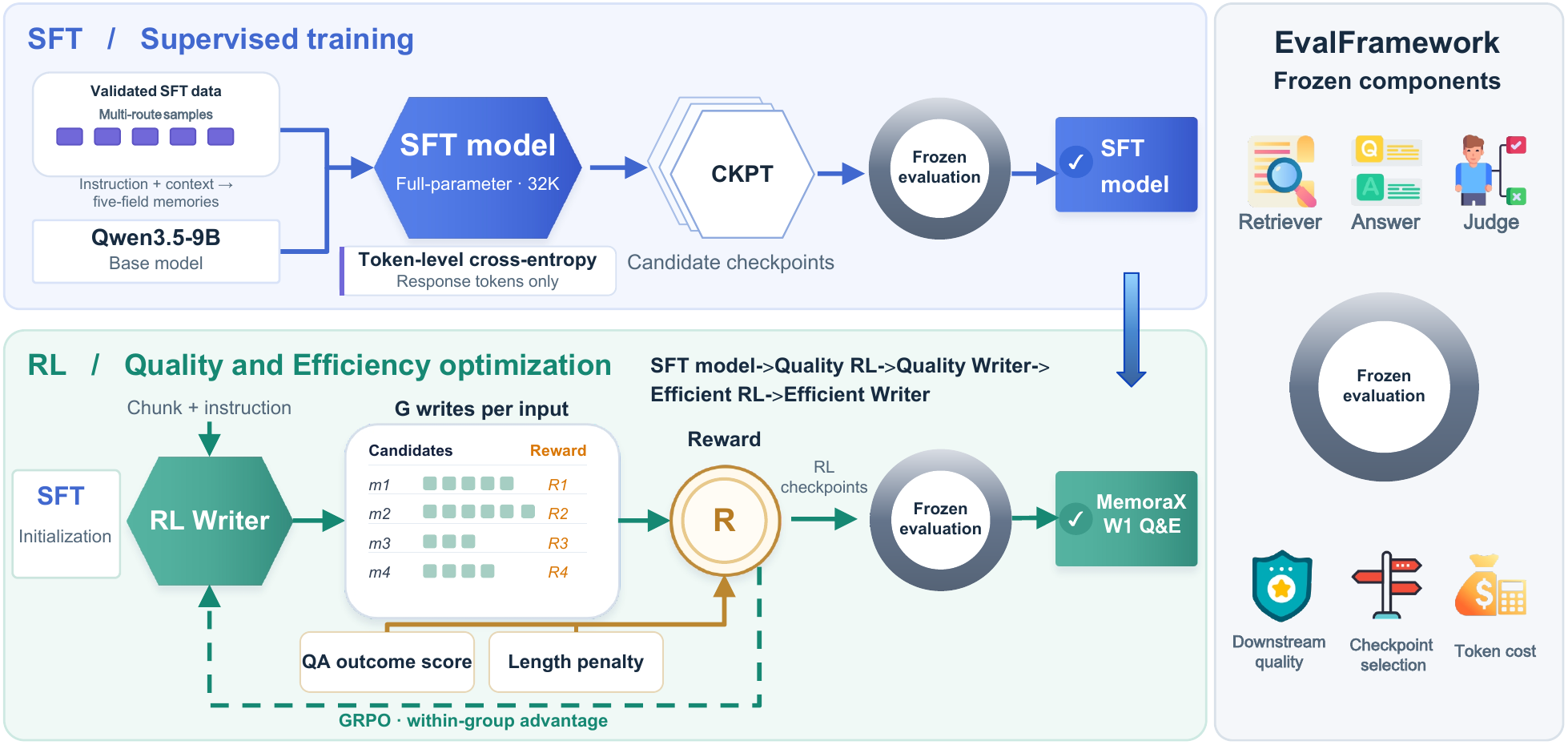}
  \caption{Two-stage training and fixed-pipeline evaluation of \modelname{}. SFT is followed by two sequential GRPO phases using the same reward formulation, which combines downstream QA with an output-length penalty. The quality-oriented phase places greater relative weight on downstream QA, whereas the efficiency-oriented phase starts from the Quality Writer checkpoint and places greater emphasis on the output-length penalty. During checkpoint selection and token-cost evaluation, \evaluationframeworkname{} holds the retriever, answer model, and judge fixed.}
  \label{fig:training_pipeline}
\end{figure}

This chapter presents the two-stage training methodology for \modelname{}, as illustrated in Figure~\ref{fig:training_pipeline}. In the first stage, full-parameter SFT adapts \qwennineb{} on validated multi-route memory-writing samples to obtain the \sftmodelname{}. The RL stage then proceeds in two sequential phases using GRPO with the same reward formulation, which combines downstream QA and an output-length penalty. The quality-oriented phase places greater relative weight on downstream QA, whereas the efficiency-oriented phase continues from the Quality Writer checkpoint with greater emphasis on the output-length penalty. The same task formulation and five-field memory schema are used throughout training.

\subsection{Supervised Fine-Tuning}
\label{sec:sft}

Supervised fine-tuning adapts a general-purpose language model to the memory-writing task by supervising decisions about when to write, what information to retain, and how to represent it consistently. These decisions require the joint modeling of information selection, subject attribution, temporal and state expressions, source attribution, and redundancy control.

\paragraph{Memory-writing supervision.} Each training sample pairs a task instruction and bounded context with a serialized \texttt{memories} target. The five-field schema defined in \ifSubfilesClassLoaded{the Task Formulation chapter}{Section~\ref{sec:overview}} specifies a joint target comprising factual content and its semantic category, subject, predicate relation, and source identifiers. This formulation enables all fields to be learned within a single autoregressive generation process. Multi-route samples extend this supervision across domains and extraction perspectives, encouraging the model to adapt the scope and formulation of its writes to the task instruction.

\paragraph{Selective and incremental writes.} The supervision targets include both non-empty memories and empty outputs. Non-empty targets supervise the identification and expression of information worth retaining, whereas empty targets supervise abstention when the context provides no information that warrants a new write. Under the add-only protocol, information that appears only in history and is not re-expressed, confirmed, or changed in the current turn is omitted, while explicit corrections or state changes produce only new incremental records. This supervision encourages selective and incremental writing rather than indiscriminate extraction.

\paragraph{Training objective.} For a set of $N$ supervised samples, let $x_i$ denote the instruction, context, and other conditioning information provided by the chat template for the $i$-th sample. Let $y_i=(y_{i,1},\ldots,y_{i,T_i})$ denote the supervised target-token sequence selected by the chat template and loss mask, where $T_i$ is the number of valid target tokens. The target consists primarily of the serialized \texttt{memories} and includes response-termination or suffix tokens when these are supervised by the template. Input tokens, padding, and other masked positions are excluded from the target sequence. We optimize the standard autoregressive cross-entropy objective:
\begin{equation}
  \mathcal{L}_{\mathrm{SFT}}(\theta) =
  -\frac{1}{\sum_{i=1}^{N}T_i}
  \sum_{i=1}^{N}\sum_{t=1}^{T_i}
  \log p_{\theta}\!\left(y_{i,t}\mid x_i,y_{i,<t}\right).
  \label{eq:sft_loss}
\end{equation}
Here, $p_{\theta}(y_{i,t}\mid x_i,y_{i,<t})$ is the probability assigned to the $t$-th target token given the input and preceding target tokens.

\paragraph{Full-parameter adaptation.} Memory writing couples information selection, semantic organization, and structured generation within the same context. Accordingly, we adopt full-parameter supervised fine-tuning to jointly adapt the model's contextual representations and generative behavior to the task, rather than reducing memory writing to output reformatting alone. A single autoregressive model generates the complete memory list, with consistent instructions and output protocols during training and inference. This avoids separate field predictors and the additional interfaces needed to align them.

\paragraph{Model selection.} Training and validation losses measure agreement with reference writes, but they do not fully capture whether the resulting memories support downstream retrieval and question answering. We therefore select the \sftmodelname{} checkpoint through downstream evaluation under \evaluationframeworkname{}, with the retriever, answer model, and judge held fixed, rather than according to loss alone. The selected checkpoint subsequently serves as the initialization for quality-oriented RL.

\ifSubfilesClassLoaded{
  \ifreportcitations
    \printbibliography
  \fi
}{}

\end{document}

\subsection{Reinforcement Learning for Quality and Efficiency}
\label{sec:training_rl}

We initialize the second stage from the \sftmodelname{} checkpoint selected in \ifSubfilesClassLoaded{the SFT section}{Section~\ref{sec:sft}}. Supervised fine-tuning teaches reliable structured memory writing, but imitating reference outputs alone neither directly optimizes downstream answer quality nor shows which details can be omitted without hurting QA. Simply prompting the Quality Writer to be concise barely reduces output length on the diagnostic split in \ifSubfilesClassLoaded{the model unification study}{Section~\ref{sec:unification_routes}}, and using shorter reference targets does not by itself ensure that the model distinguishes redundant wording from facts needed to answer questions. We therefore apply reinforcement learning in two sequential phases under the same GRPO framework, as illustrated in \ifSubfilesClassLoaded{the two-stage training overview}{Figure~\ref{fig:training_pipeline}}: quality-oriented RL starts from the \sftmodelname{} checkpoint---which produces shorter memories with lower downstream accuracy---and optimizes downstream QA utility under a relaxed length penalty to obtain Quality Writer; efficiency-oriented RL then continues from Quality Writer with a strengthened relative length penalty to jointly optimize offline QA score and output length, obtaining Efficient Writer. We first construct chunk-level QA signals for RL, then optimize the writer under GRPO with phase-specific reward settings, and finally analyze the training dynamics and quality--storage trade-off.

\subsubsection{RL Data Construction}
\label{sec:rl_data_construction}

\paragraph{Input reuse and isolation.}
RL reuses the SFT writing instruction, window format (\ifSubfilesClassLoaded{the supervised sample construction section}{Section~\ref{sec:annotation_sample_construction}}), and five-field output schema (\ifSubfilesClassLoaded{the System Overview section}{Section~\ref{sec:memory_schema}}), keeping the same interface across training and inference. Each RL input is a single source chunk whose \texttt{history\_turns} block is left empty. During RL, we pair each training chunk with questions about the information the writer should retain or omit. During rollout, the writer sees only the source chunk and writing instruction, while questions, gold answers, and rubrics are visible only to the downstream scoring pipeline.

\paragraph{Evidence-anchored QA construction.}
For each training chunk, we generate two types of chunk-level questions with rubrics tied to supporting source messages, and review them together to remove duplicates and cross-question leakage. Retention questions check facts from the current segment across three common errors:
\begin{itemize}[nosep]
  \item \textbf{Critical details (W1):} test whether required qualifiers and numerical values are retained.
  \item \textbf{Attribution (W2):} test whether facts stay bound to the right entity, event, or source.
  \item \textbf{Temporal and state updates (W3):} test whether superseded states stay separate from current ones.
\end{itemize}
We filter standard retention questions with two checks. First, we prompt the answer model with only the question and an empty memory, discarding items that receive any credit with empty memory to remove questions answerable from general knowledge or question wording alone. Second, we provide the source chunk directly to the answer model: we verify answerability and audit the supporting evidence and rubrics, with additional review for harder items. Omission questions test chunks whose writing instructions ask the writer to ignore specific information: paired checks confirm that the answer model recovers the target fact when its supporting evidence is present and abstains when that evidence is removed. Figure~\ref{fig:training_rl_qa_reward} summarizes this question construction, verification, and reward computation pipeline.

\begin{figure}[!t]
  \centering
  \includegraphics[width=\linewidth]{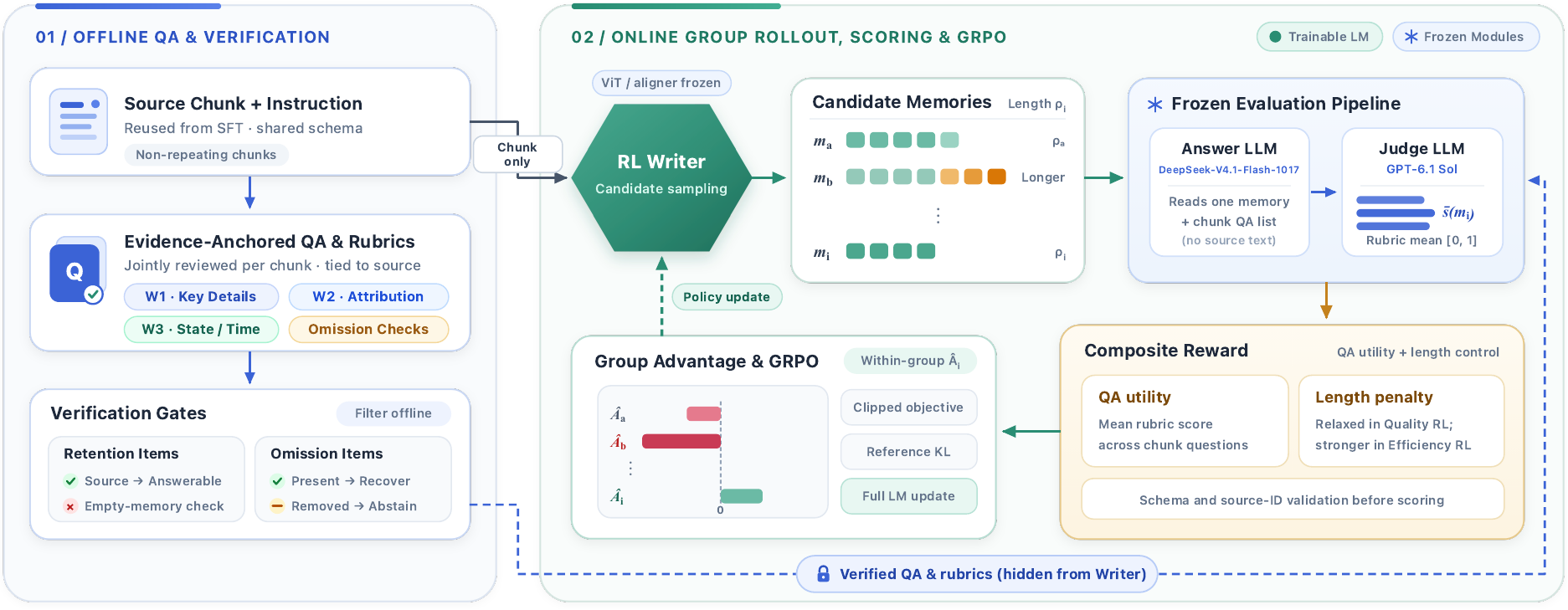}
  \caption{RL question construction, verification, and group reward pipeline. Evidence-anchored QA pairs are filtered offline and hidden from the writer. During training, the writer samples multiple candidate memory sets per chunk, a frozen answer model answers the chunk's questions from one candidate memory set at a time, and a frozen judge scores each answer against the rubric before length penalties enter the GRPO reward.}
  \label{fig:training_rl_qa_reward}
\end{figure}

\paragraph{Data scale and monitoring splits.}
Within each RL phase, training uses each distinct chunk without repetition. To track quality enhancement and compression dynamics offline, we evaluate checkpoints on three disjoint 200-question internal monitoring sets totaling 298 chunks and 600 questions: \textbf{\mbox{Set-A}} (general single-chunk W1--W3 and omission checks), \textbf{\mbox{Set-B}} (longer, higher-density contexts), and \textbf{\mbox{Set-C}} (difficulty-graded), all with zero chunk, source-group, or text overlap against either RL phase's training data. These sets measure single-chunk offline QA and are reported separately from the end-to-end benchmarks in \ifSubfilesClassLoaded{the Evaluation chapter}{Section~\ref{sec:evaluation}}.

\subsubsection{RL Training and Reward Design}
\label{sec:rl_training_reward}

\paragraph{Rollout and batch scoring.}
Both RL phases apply GRPO~\parencite{deepseekmath_2024} to all language-model parameters of the writer while freezing each phase's initial reference policy and using the same frozen answer and judge models across both phases: quality-oriented RL initializes from the \sftmodelname{} checkpoint to obtain Quality Writer, and efficiency-oriented RL subsequently initializes from Quality Writer to obtain Efficient Writer. For each chunk $x$, the policy samples multiple candidate memory sets $m_i$, balancing group variance against online scoring latency. Following component-separated evaluation~\parencite{hymemory_2026,longmemeval_2025}, a frozen answer model reads one candidate memory set with the chunk's question list, without source text or gold answers, and returns responses. A frozen judge scores each response in $[0,1]$ against the rubric, and averaging over the chunk's questions gives $\bar{s}(m_i)$.

\paragraph{Composite reward.}
Both phases share the same composite reward structure combining QA utility with a relative length penalty; the phases differ in the strength of the length penalty. Source-chunk length varies widely across conversations, so we follow Hy-Memory~\parencite{hymemory_2026} and define the length penalty relative to the source chunk rather than against a fixed token cap. In quality-oriented RL, the length penalty is relaxed so optimization prioritizes improving downstream QA utility by retaining richer supporting facts while allowing longer memories; in efficiency-oriented RL, the length penalty is strengthened to encourage concise memories while preserving information needed for downstream answers. Candidates are checked for schema and source-ID validity before scoring. Format validity remained above $99\%$ across standard RL checkpoints.

\paragraph{Optimization.}
Within each chunk, we standardize the candidate rewards into group advantages using the group mean and sample standard deviation. We optimize the clipped GRPO objective with a small Kullback--Leibler (KL) penalty toward each phase's frozen initial reference policy. We select the Quality Writer checkpoint from quality-oriented RL through downstream validation in \evaluationframeworkname{} with fixed downstream components prior to initializing efficiency-oriented RL.

\subsubsection{Training Dynamics and Operating-Point Selection}
\label{sec:rl_compression_dynamics}

\paragraph{Training dynamics.}
Whereas the training-time length penalty is defined relative to each source chunk, Figure~\ref{fig:training_rl_dynamics} and Table~\ref{tab:rl_shortmem_eval} report output length relative to the Quality Writer on the same inputs. Figure~\ref{fig:training_rl_dynamics} tracks the two sequential RL phases on the three internal fixed sets under the unified fixed-set protocol. Starting from the shorter, lower-scoring \sftmodelname{} checkpoint (32.2\% relative pooled storage and a three-set mean offline QA score of 76.68), quality-oriented RL under a relaxed length penalty expands retained detail toward the 100.0\% Quality Writer baseline while raising offline QA by 15.81 points to 92.49. Continuing from Quality Writer under a strengthened length penalty, efficiency-oriented RL then reduces relative pooled storage---total valid serialized memory tokens across all 298 chunks divided by the Quality Writer total---down to 47.9\% while retaining an offline QA score of 89.36.

\begin{figure}[!t]
  \centering
  \includegraphics[width=\linewidth]{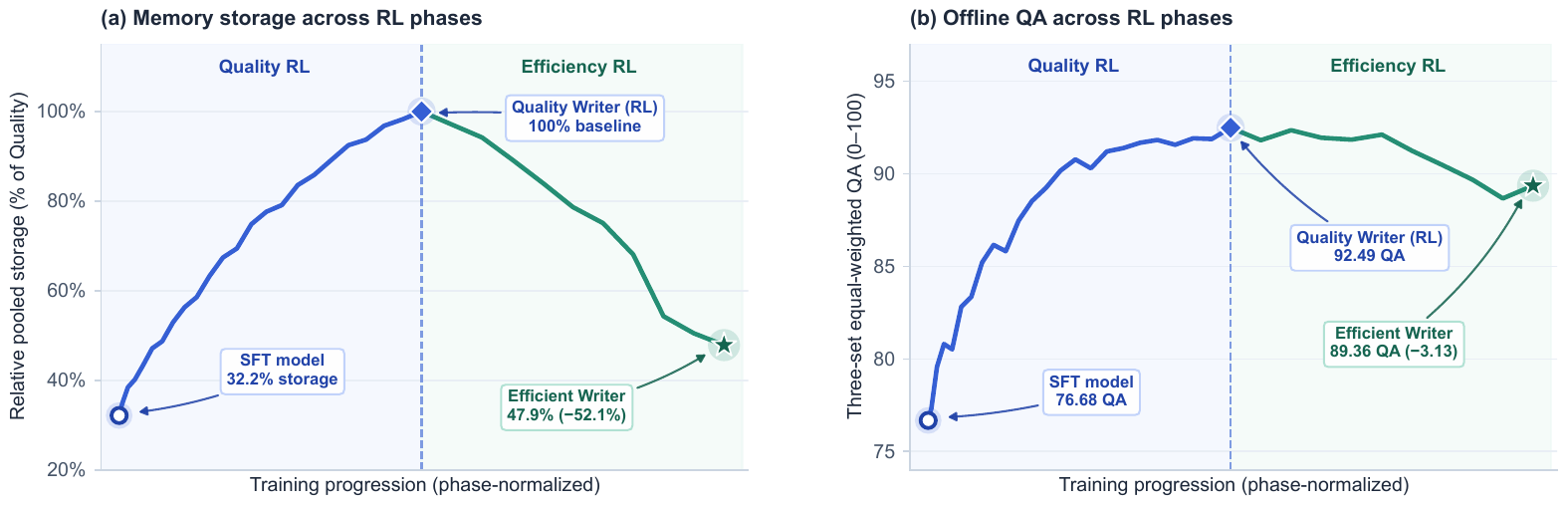}
  \caption{Sequential RL training dynamics on the three internal fixed sets across the two RL phases---Phase~1: quality-oriented RL (\sftmodelname{} to Quality Writer) and Phase~2: efficiency-oriented RL (Quality Writer to Efficient Writer)---with progress normalized separately within each phase: (a) relative pooled serialized memory storage normalized to the Quality Writer baseline and (b) three-set equal-weighted offline QA.}
  \label{fig:training_rl_dynamics}
\end{figure}

\paragraph{Quality--storage trade-off and checkpoint selection.}
Table~\ref{tab:rl_shortmem_eval} summarizes unified fixed-set results across the \sftmodelname{}, Quality Writer, and Efficient Writer. Quality-oriented RL lifts three-set offline QA from 76.68 to 92.49 (+15.81 points) as pooled storage grows from 32.2\% to the 100.0\% baseline. Starting from Quality Writer, Efficient Writer then reduces pooled storage across all chunks to 47.9\% of the Quality Writer baseline, saving 52.1\% of total storage while three-set QA declines by only 3.13 points, an average cost of about 0.60 QA points per 10 percentage points of Quality Writer baseline storage saved (still +12.68 points above the \sftmodelname{}).

\begin{table}[!t]
  \centering
  \footnotesize
  \setlength{\tabcolsep}{2.1pt}
  \caption{Unified fixed-set evaluation on the three internal 200-question sets (298 chunks, 600 questions). Per-set columns report chunk-weighted QA (0--100) and mean length over valid chunks relative to the Quality Writer baseline; \textbf{Avg QA} averages equally across the three sets, and \textbf{Rel.\ Storage} sums valid serialized memory tokens across all 298 chunks relative to the Quality Writer ($\Delta$).}
  \label{tab:rl_shortmem_eval}
  \begin{tabular*}{\linewidth}{@{\extracolsep{\fill}}lccccc@{}}
    \toprule
    \textbf{Model} & \textbf{Set-A (74)} & \textbf{Set-B (74)} & \textbf{Set-C (150)} & \textbf{Avg QA} & \textbf{Rel.\ Storage ($\Delta$)} \\
    & (QA / Rel.) & (QA / Rel.) & (QA / Rel.) & & \\
    \midrule
    \sftmodelname{} & 74.67 / 32.3\% & 80.71 / 32.1\% & 74.67 / 32.1\% & 76.68 & 32.2\% ($-67.8\%$) \\
    Quality Writer (RL) & 91.37 / 100.0\% & 94.78 / 100.0\% & 91.31 / 100.0\% & 92.49 & 100.0\% ($0.0\%$) \\
    \textbf{Efficient Writer} & \textbf{89.01 / 49.3\%} & \textbf{89.43 / 44.7\%} & \textbf{89.64 / 49.0\%} & \textbf{89.36} & \textbf{47.9\% ($-52.1\%$)} \\
    \bottomrule
  \end{tabular*}
\end{table}

Figure~\ref{fig:training_rl_quality_cost} plots both sequential RL trajectories in the storage--QA plane. Expanding from the \sftmodelname{} to Quality Writer under a relaxed length penalty follows a lower trajectory, whereas compressing back from Quality Writer to Efficient Writer under a strengthened length penalty shows higher offline QA at similar storage levels over the displayed overlap. These trajectories support first improving QA and then applying stronger length control: near half of the Quality Writer storage, the selected Efficient Writer scores higher than early checkpoints from the quality-oriented phase. We select Efficient Writer because it saves 52.1\% of pooled storage at a 3.13-point QA cost near half of the baseline storage and outperformed alternative RL candidates in internal end-to-end validation in \evaluationframeworkname{} prior to model freeze. We carry this Efficient Writer checkpoint together with the Quality Writer into the end-to-end evaluation in \ifSubfilesClassLoaded{the Evaluation chapter}{Section~\ref{sec:evaluation}}, where the answer model operates on evidence retrieved by each memory system.

\begin{figure}[!t]
  \centering
  \includegraphics[width=0.90\linewidth]{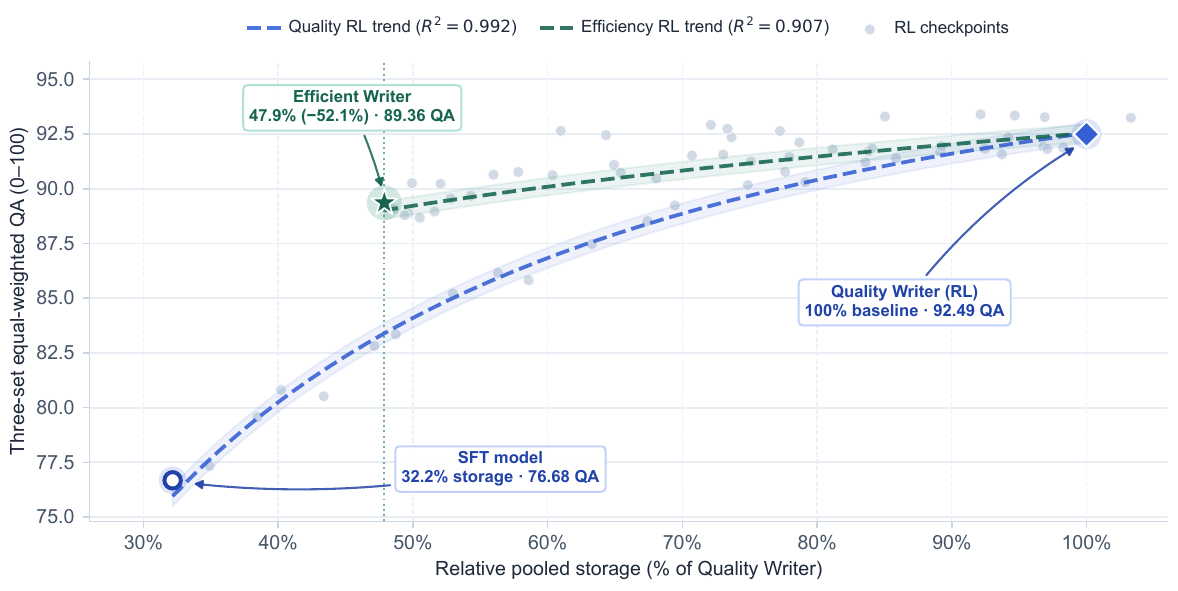}
  \caption{Relative pooled serialized memory storage (normalized to the Quality Writer baseline) versus three-set equal-weighted offline QA across both sequential RL phases, plotted over all evaluated RL checkpoints (gray): a quadratic fit in log storage over the quality-oriented RL trajectory from the \sftmodelname{} to Quality Writer including both endpoints (lower trend, $R^2=0.992$), and a linear fit in log storage over the post-initialization efficiency-oriented RL checkpoints from Quality Writer to Efficient Writer excluding the Quality Writer reference (upper trend, $R^2=0.907$). Shaded bands show descriptive $\pm 1$ residual SD (not confidence intervals). Highlighted markers indicate the \sftmodelname{}, Quality Writer (RL reference), and Efficient Writer.}
  \label{fig:training_rl_quality_cost}
\end{figure}

\ifSubfilesClassLoaded{
  \printbibliography
}{}

\end{document}

\section{Evaluation}
\label{sec:evaluation}

This section compares the end-to-end performance of memory systems on long-term memory tasks. We report results across seven capability families on our internal benchmark \benchmarkname{}, and compare against external memory systems on public long-term memory benchmarks using each benchmark's respective primary metric. Section~\ref{sec:eval_setup} sequentially introduces the benchmark composition for both evaluation tracks, the systems under comparison (including the \sftwritername{} and the \qwennineb{} base model control alongside external memory systems), memory writing and retrieval in \harnessname{}, and the unified evaluation protocol and scoring metrics in \evaluationframeworkname{}. Section~\ref{sec:eval_main_results} reports the main experimental results on \benchmarkname{} and the public benchmarks.

\subsection{Experimental Setup}
\label{sec:eval_setup}

\subsubsection{Benchmarks}
\label{sec:eval_benchmarks}

Under \evaluationframeworkname{}, both evaluation tracks share the same end-to-end pipeline of ``query $\rightarrow$ memory system $\rightarrow$ answer $\rightarrow$ judge.'' Section~\ref{sec:eval_private} uses \benchmarkname{}, covering 31 sources to report the end-to-end performance of each memory system across seven capability categories. Section~\ref{sec:eval_public} uses the public benchmarks listed below to compare against external memory systems using each benchmark's respective metric.

\benchmarkname{} is a private development benchmark used for model development and selection. Its scores should be interpreted as development-benchmark results. Public-benchmark evaluation is conducted after model selection.

Drawing on the capability taxonomy of the Agent Memory Leaderboard (AML), \benchmarkname{} comprises seven primary capability families and 25 primary subcategories, with each question assigned to exactly one primary subcategory. We report each system's end-to-end performance across the seven primary capability families.

The seven capability families cover explicit fact recall, relational and multi-hop compositional reasoning, temporal and event sequencing, memory governance, personalization and care, in-context learning and rule/procedural execution, and epistemic safety and privacy. \benchmarkname{} comprises evaluation data adapted from publicly available benchmarks and corpora, together with internally constructed evaluation data.

The public benchmarks cover long-term conversational memory (LoCoMo~\parencite{locomo_2024}, LoCoMo-Refined~\parencite{locomo_refined_2026}), persona memory (PersonaMem-32K~\parencite{personamem_2025}, PersonaMem-v2-32K~\parencite{personamem_v2_2025}), scenario and agent tasks (ScriptMem~\parencite{scriptmem_2026}, Travel, and Shop~\parencite{memoryarena_2026}), and ultra-long context (BEAM-1M~\parencite{beam_2026}). Section~\ref{sec:eval_public} reports each benchmark's primary metric separately in grouped bar charts.

\subsubsection{Systems Under Comparison}
\label{sec:eval_systems}

Our memory system \memorysystemname{} pairs the writer under evaluation with \harnessname{}. On \harnessname{}, we evaluate three model variants---the \sftwritername{} obtained by supervised fine-tuning, the quality-oriented Quality Writer, and the efficiency-oriented Efficient Writer---and include the untrained \qwennineb{} base model as a same-\harnessname{} control to isolate end-to-end gains from writer training.

The compared external baselines include Hy-Memory~\parencite{hymemory_2026}, MemOS~\parencite{memos_2025}, EverMemOS~\parencite{evermemos_2026}, Supermemory~\parencite{supermemory_2026}, Mem0~\parencite{mem0_2025}, and OpenBear AI~\parencite{openbear_2026}. Hy-Memory uses its open-source implementation with the Hy-Memory-30B-A3B. EverMemOS, Mem0, and OpenBear AI are deployed on their respective open-source implementations, each configured with \dsvflash{} as the writer. MemOS and Supermemory are accessed via their respective APIs, with memory writing and retrieval handled by their hosted services.
\begin{reportnote}[Key finding.]
The reported evaluations show that a dedicated writer achieves leading end-to-end performance among the systems evaluated in this report using only a lightweight, fixed harness, without relying on a complex production memory system.
\end{reportnote}

To isolate the writer's contribution from system-specific engineering, we therefore use \harnessname{}, a lightweight harness with a fixed \texttt{Add}/\texttt{Search} workflow and shared downstream settings, requiring no extensive tuning or optimization.

Section~\ref{sec:eval_memory_writing_retrieval} details the memory writing and retrieval pipeline in \harnessname{} shared by the \sftwritername{}, Quality Writer, Efficient Writer, and the \qwennineb{} base model.

\subsubsection{Memory Writing and Retrieval in \harnessname{}}
\label{sec:eval_memory_writing_retrieval}

Building on the four-stage evaluation architecture in \ifSubfilesClassLoaded{the System Overview section}{Section~\ref{sec:evaluation_harness}}, \harnessname{} provides a unified memory writing (\texttt{Add}) and evidence retrieval (\texttt{Search}) pipeline for all evaluated writers.

\paragraph{Memory Writing (\texttt{Add}).}
\harnessname{} applies a unified tokenizer to segment source inputs under a fixed token budget and assign source identifiers. It then constructs history-aware windows that pair the preceding context with the current segment. The writer under evaluation converts each window into structured memories following the structured memory protocol in \ifSubfilesClassLoaded{the Memory Schema section}{Section~\ref{sec:memory_schema}}. After validation, structured memories, vector indexes, and provenance links are written atomically.

\paragraph{Evidence Retrieval (\texttt{Search}).}
\harnessname{} performs exact vector search, retrieves structured memories together with their provenance, and applies deduplication and coverage filtering. It returns the resulting evidence in source order for the downstream \texttt{answer} stage.

All writers evaluated on \harnessname{}, including the \sftwritername{}, the Quality Writer, the Efficient Writer, and the base model, share the same segmentation budget, writing protocol, transactional writes, and \texttt{Search} configuration, so that downstream writing and retrieval conditions remain identical across evaluations.

\subsubsection{Protocol, Fairness, and Metrics}
\label{sec:eval_protocol}

All systems are evaluated under \evaluationframeworkname{}, a unified evaluation wrapper that sends memory-writing requests to individual systems, receives their ordered evidence, and performs the \texttt{answer} and \texttt{judge} stages. Each system retains control over its memory-writing and retrieval implementations. Each run uses an isolated memory space; static tasks write first and then query, whereas incremental tasks read the committed prefix at each checkpoint. Memory-writing requests contain only permitted source text and metadata; queries, gold answers, and rubrics are excluded from the writing stage; \texttt{answer} consumes the ordered evidence returned by the memory system. Across all systems in both evaluation tracks, we uniformly use \dsvflash{} as the answer model and \gptsixone{} as the judge model.

In the \benchmarkname{} evaluation (Section~\ref{sec:eval_private}), each system starts from an empty memory bank and independently performs writing and retrieval before unified answering and judging, so cross-system comparisons evaluate complete memory systems (\memorysystemname{} against external memory systems) end-to-end; meanwhile, within \harnessname{}, fixing the \texttt{Add} and \texttt{Search} pipeline described in Section~\ref{sec:eval_memory_writing_retrieval} isolates differences among the \sftwritername{}, Quality Writer, Efficient Writer, and the \qwennineb{} base model to the writer itself. All systems share the same datasets and task checkpoints, the unified answer and judge models noted above, and the source-specific scoring components.

Cross-system comparisons on the public benchmarks (Section~\ref{sec:eval_public}) likewise follow \evaluationframeworkname{}. All systems share the same data splits, the unified answer and judge models noted above, and each benchmark's scoring and aggregation rules, so scores directly reflect each system's end-to-end performance under this protocol. Writing, retrieval, timeout, and retry follow each system's officially recommended configuration so as to reflect its full service capability.

The two evaluation tracks use distinct aggregation methods. On \benchmarkname{}, each source retains its source-specific metric, and both the overall score and the seven category scores are computed with equal weight per question (the \emph{question-weighted display score}). For the public benchmarks, rather than computing a single cross-benchmark aggregate score, we report each benchmark's corresponding metric separately under \evaluationframeworkname{}: For LoCoMo, we report the official overall score: Categories 1–4 use F1-based scoring, Category 5 uses the official binary rule. All questions contribute equally to the overall score. LoCoMo-Refined reports question-level accuracy judged by an LLM judge; PersonaMem-32K, PersonaMem-v2-32K, and ScriptMem all report exact-match accuracy based on option matching; BEAM-1M reports the mean LLM-judge score in nugget evaluation; and MemoryArena Travel and Shop report soft Progress Score (sPS) and Task Progress Score (PS), respectively. Each metric is used only to compare systems within the same benchmark, without directly comparing or averaging scores across benchmarks.

\subsection{Main Results}
\label{sec:eval_main_results}

\subsubsection{\benchmarkname{}: End-to-End Results}
\label{sec:eval_private}

Table~\ref{tab:eval_private} reports the end-to-end results on \benchmarkname{}, showing the overall score separately from the seven capability scores.

\begin{table}[!t]
  \centering
  \caption{End-to-end results on \benchmarkname{}. The first four rows denote \memorysystemname{} instances on the same \harnessname{}, using \qualitymodelname{}, \efficientmodelname{}, the supervised fine-tuning checkpoint, and the untrained \qwennineb{} base model as their writers, respectively; the supervised fine-tuning checkpoint is the initialization for Quality Writer. The remaining rows are external systems with their own writing and retrieval implementations. Scores are question-weighted and reported on a 0--100 scale. \textbf{Bold}: highest reported score in each column. \underline{Underline}: second-highest distinct reported score. ICL: in-context learning.}
  \label{tab:eval_private}
  \definecolor{PrivateInk}{HTML}{243E5B}
  \definecolor{PrivateMuted}{HTML}{586A7F}
  \newcommand{\privateheader}[1]{\textcolor{PrivateInk}{\textbf{#1}}}
  \newcommand{\privatebest}[1]{\textbf{#1}}
  \newcommand{\PrivateRows}{%
  \PrivateRow{MemoraX W1 (Quality)}{75.54}{82.81}{77.35}{85.38}{72.54}{57.57}{36.84}{87.22}%
  \PrivateRow{MemoraX W1 (Efficient)}{71.78}{78.69}{72.16}{78.53}{72.27}{61.45}{32.87}{84.57}%
  \PrivateRow{\sftwritername{}}{63.92}{70.09}{67.97}{63.50}{67.59}{52.35}{24.21}{84.11}%
  \PrivateRow{\qwennineb{}}{56.54}{61.77}{58.94}{57.33}{57.68}{41.10}{22.27}{81.41}%
  \PrivateRow{Hy-Memory}{53.38}{59.09}{54.53}{50.68}{59.38}{44.02}{18.60}{77.39}%
  \PrivateRow{MemOS}{41.39}{46.14}{39.76}{34.12}{37.67}{39.95}{15.32}{84.82}%
  \PrivateRow{EverMemOS}{64.99}{73.66}{69.21}{66.58}{67.64}{55.34}{19.13}{79.97}%
  \PrivateRow{Supermemory}{58.31}{65.79}{59.84}{50.73}{66.61}{52.74}{24.50}{81.81}%
  \PrivateRow{Mem0}{57.60}{64.77}{56.98}{52.73}{68.52}{57.82}{15.82}{80.09}%
  \PrivateRow{OpenBear AI}{37.55}{28.16}{35.01}{32.79}{50.14}{39.57}{15.01}{80.59}%
}
\ExplSyntaxOn

\int_step_inline:nn {8}
  {
    \cs_set:cpn {private_max_#1} {-1}
    \cs_set:cpn {private_second_#1} {-1}
  }

\cs_set_protected:Npn \PrivateRow #1#2#3#4#5#6#7#8#9
  {
    \int_zero:N \l_tmpa_int
    \clist_map_inline:nn {#2,#3,#4,#5,#6,#7,#8,#9}
      {
        \int_incr:N \l_tmpa_int
        \str_if_eq:nnF {##1} {---}
          { \private_rank:nn {\int_use:N \l_tmpa_int} {##1} }
      }
  }
\cs_set_protected:Npn \private_rank:nn #1#2
  {
    \fp_compare:nTF {#2 > \use:c {private_max_#1}}
      {
        \cs_set:cpx {private_second_#1} {\use:c {private_max_#1}}
        \cs_set:cpn {private_max_#1} {#2}
      }
      {
        \fp_compare:nT
          {\use:c {private_second_#1} < #2 < \use:c {private_max_#1}}
          {\cs_set:cpn {private_second_#1} {#2}}
      }
  }
\PrivateRows

\cs_set_protected:Npn \private_cell:nn #1#2
  {
    \str_if_eq:nnTF {#2} {---}
      {\textcolor{PrivateMuted}{---}}
      {
        \fp_compare:nTF {#2 = \use:c {private_max_#1}}
          {\textbf{#2}}
          {
            \fp_compare:nTF {#2 = \use:c {private_second_#1}}
              {\underline{#2}}
              {#2}
          }
      }
  }
\cs_set:Npn \PrivateRow #1#2#3#4#5#6#7#8#9
  {
    #1 & \private_cell:nn {1}{#2} & \private_cell:nn {2}{#3}
       & \private_cell:nn {3}{#4} & \private_cell:nn {4}{#5}
       & \private_cell:nn {5}{#6} & \private_cell:nn {6}{#7}
       & \private_cell:nn {7}{#8} & \private_cell:nn {8}{#9} \\
  }
\ExplSyntaxOff
  \renewcommand{\arraystretch}{1.30}
  \newcommand{\privateheadercell}[1]{%
    {\renewcommand{\arraystretch}{1}\begin{tabular}[c]{@{}c@{}}#1\end{tabular}}%
  }
  \small
  \setlength{\tabcolsep}{2.5pt}
  \begin{tabular*}{\linewidth}{@{\extracolsep{\fill}}lc*{7}{c}@{}}
    \toprule
    & & \multicolumn{7}{c}{\privateheader{Capability scores}} \\
    \cmidrule(l){3-9}
    \privateheadercell{\privateheader{System}} & \privateheadercell{\privateheader{Overall}}
      & \privateheadercell{\privateheader{Fact}\\\privateheader{Recall}}
      & \privateheadercell{\privateheader{Multi-hop}}
      & \privateheadercell{\privateheader{Temporal}}
      & \privateheadercell{\privateheader{Governance}}
      & \privateheadercell{\privateheader{Personal-}\\\privateheader{ization}}
      & \privateheadercell{\privateheader{ICL \&}\\\privateheader{Rules}}
      & \privateheadercell{\privateheader{Safety \&}\\\privateheader{Privacy}} \\
    \midrule
    \PrivateRows
    \bottomrule
  \end{tabular*}
\end{table}

\paragraph{Overall results.}
Quality Writer and Efficient Writer obtain overall scores of 75.54 and 71.78, respectively, exceeding all other evaluated systems in end-to-end performance across the seven primary capability families of \benchmarkname{}. Both variants improve over the \qwennineb{} base model by 19.00 and 15.24 points, respectively; the intermediate \sftwritername{} scores 63.92, which is 7.38 points above the base model and 11.62 and 7.86 points below Quality Writer and Efficient Writer, respectively, and is below EverMemOS (64.99) in overall score. Efficient Writer scores 3.76 points lower than Quality Writer overall but remains above all external systems. Quality Writer achieves the highest score in six capability categories, with improvements over the \qwennineb{} base model of 28.05, 21.04, and 18.41 points in Temporal Sequence, Fact Recall, and Multi-hop Reasoning, respectively. Efficient Writer achieves the highest score in Personalization and is roughly comparable to MemOS in Safety \& Privacy.

\paragraph{Capability analysis.}
Even in in-context learning and rule/procedural execution, where scores are generally low across systems, Quality Writer and Efficient Writer improve over the \qwennineb{} base model by 14.57 and 10.60 points, respectively, indicating that the training gains also extend to rule and procedural execution. The \sftwritername{} improves over the base model by 1.94 points in this category, whereas Quality Writer and Efficient Writer add 12.63 and 8.66 points over the \sftwritername{}, respectively. Across all seven capability categories, the \sftwritername{} improves over the base model by between 1.94 points (ICL \& Rules) and 11.25 points (Personalization). Quality Writer and Efficient Writer exhibit different capability profiles under their respective reward weightings: Efficient Writer outperforms Quality Writer and Mem0 in Personalization but scores 5.19 and 6.85 points lower than Quality Writer in Multi-hop Reasoning and Temporal Sequence, respectively. This pattern suggests that preference-related information is well preserved, whereas relational and temporal details are more sensitive to compression. In Safety \& Privacy, Quality Writer and Efficient Writer improve over the \qwennineb{} base model by 5.81 and 3.16 points, respectively; the \sftwritername{} improves by 2.70 points, and Efficient Writer exceeds the \sftwritername{} by only 0.46 points.

\subsubsection{Public Benchmarks: Cross-System Comparison}
\label{sec:eval_public}

Figure~\ref{fig:eval_barchart_public} presents end-to-end results on eight public benchmarks using grouped bar charts. Each group of bars corresponds to one benchmark, and system scores are compared only within that benchmark.

\ifSubfilesClassLoaded{
  \begin{figure}[!t]
    \centering
    \includegraphics[width=\linewidth]{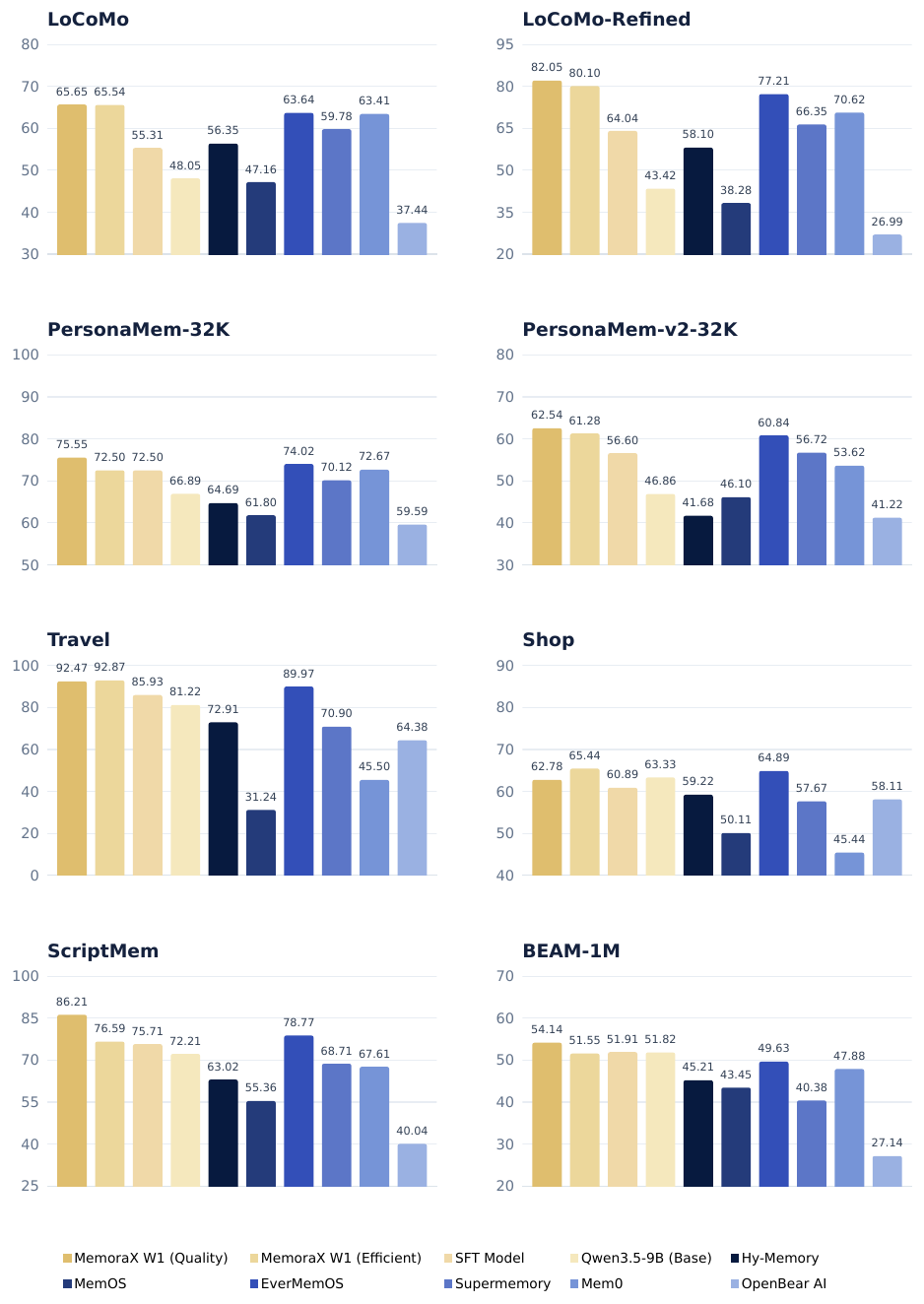}
    \caption{End-to-end results on eight public benchmarks. MemoraX W1 (Quality), MemoraX W1 (Efficient), and the \sftwritername{} denote three \memorysystemname{} instances using Quality Writer, Efficient Writer, and the supervised fine-tuning checkpoint, respectively; \qwennineb{} is the untrained base model on the same \harnessname{}. Across these benchmarks, the highest score in each is achieved by either our Quality or Efficient model: Quality Writer leads on six, while Efficient Writer leads on Travel and Shop. Compare bar heights only within the same benchmark. Bar colors identify systems.}
    \label{fig:eval_barchart_public}
  \end{figure}
}{}

\paragraph{Public benchmark results.}
Quality Writer achieves the highest score on six of the eight public benchmarks, while Efficient Writer obtains the highest score on Travel and Shop, demonstrating complementary quality- and efficiency-oriented strengths across the current evaluation suite. Figure~\ref{fig:eval_barchart_public} reports the per-benchmark scores for all evaluated systems. The \sftwritername{} improves over the \qwennineb{} base model on seven of the eight public benchmarks, with gains ranging from 0.09 points on BEAM-1M to 20.62 points on LoCoMo-Refined, while scoring 2.44 points lower on Shop; Quality Writer exceeds the \sftwritername{} on all eight benchmarks, and Efficient Writer is higher on the remaining six, tied on PersonaMem-32K (72.50), and 0.36 points lower on BEAM-1M. On Travel, Quality Writer and Efficient Writer are roughly comparable (differing by 0.40 points) and exceed the \sftwritername{} by 6.54 and 6.94 points, respectively. Relative to the \qwennineb{} base model, both variants improve by more than 10 points on LoCoMo-Refined, LoCoMo, PersonaMem-v2-32K, and Travel; the \sftwritername{} improves by more than 10 points only on LoCoMo-Refined (20.62) and by 7.26, 9.74, and 4.71 points on LoCoMo, PersonaMem-v2-32K, and Travel, respectively. On BEAM-1M, Quality Writer improves by 2.32 points while Efficient Writer remains roughly comparable to the base model; the \sftwritername{} scores 51.91, close to both the base model (51.82) and Efficient Writer (51.55). On Shop, Quality Writer is roughly comparable to the base model (-0.55), while Efficient Writer scores 2.11 points higher; the \sftwritername{} scores 60.89, 2.44 points lower than the base model.

\paragraph{Training transfer.}
The same-\harnessname{} base comparison further shows that the benefits of writer training extend beyond \benchmarkname{}. The \sftwritername{} already improves over the \qwennineb{} base model on seven of the eight public benchmarks, indicating that part of the gain originates from supervised fine-tuning; the two RL phases add further improvements, most notably on LoCoMo-Refined (18.01 and 16.06 points for Quality Writer and Efficient Writer over the \sftwritername{}, respectively) and Travel (6.54 and 6.94 points, respectively). The Travel results indicate that memories produced under the stronger length-penalty weighting of Efficient Writer can still support constraints across subtasks; the \sftwritername{} already reaches 85.93 on Travel (4.71 points above the base model), indicating that part of this gain is already present after supervised fine-tuning. Sensitivity to this compression differs across tasks: Quality Writer and Efficient Writer are roughly comparable on Travel, whereas Efficient Writer scores 9.62 points lower than Quality Writer on ScriptMem; the \sftwritername{} scores 75.71 on ScriptMem, only 0.88 points below Efficient Writer and 10.50 points below Quality Writer, suggesting that the gap is more associated with gains from quality-oriented RL over the \sftwritername{} than with efficiency-oriented compression alone. Because the \qwennineb{} base model already approaches or exceeds external baselines on BEAM-1M and Shop, optimizing the writer alone yields smaller marginal gains on these tasks.

\FloatBarrier

\subsection{Scaling Down Memory Writers}
\label{sec:eval_scaling_down}

Building on our existing memory-writing data and training infrastructure, we explore the feasibility of scaling down dedicated memory writers. Preliminary experiments on \benchmarkname{} show that the 0.8B writer achieves a 22.87-point improvement in overall score over its base model. Despite having less than one-tenth as many parameters, it achieves approximately 90.4\% of the overall score of the 9B Quality Writer.

These results highlight the potential of on-device memory writing and device--cloud collaboration. Lightweight, specialized writers could enable smartphones, personal computers, and other edge devices to extract and organize memories locally with low latency, while more computationally intensive tasks could be handled in the cloud. This approach could reduce the transmission of sensitive interaction data, enhance user privacy and data security, and enable more personalized AI experiences.

\ifSubfilesClassLoaded{
  \ifreportcitations
    \printbibliography
  \fi
}{}

\end{document}

\section{Further Exploration: Unifying Quality and Efficiency}
\label{sec:model_unification}

\ifSubfilesClassLoaded{The Training Methodology chapter}{Section~\ref{sec:training}} trains Quality Writer and Efficient Writer as two separate models, and \ifSubfilesClassLoaded{the Evaluation chapter}{Section~\ref{sec:evaluation}} evaluates them independently inside \evaluationframeworkname{}. Serving both checkpoints increases weight-memory requirements and complicates request routing when incoming requests mix detailed and compact writes. In this section, we test whether a single dense model can reproduce both writers using only a system prompt. Such a model can handle mixed Quality and Efficient requests in one batch without keeping two sets of weights.

\subsection{Experimental Setup and Evaluation Protocol}
\label{sec:unification_setup}

We treat unification as a dual-teacher problem using the two trained writer checkpoints from \ifSubfilesClassLoaded{the Training Methodology chapter}{Section~\ref{sec:training}} as frozen teachers: Quality Writer is the Quality teacher, and Efficient Writer is the Efficient teacher. Every unified model is evaluated directly against these two teachers.

At inference, we append a mode instruction to the unified model's system prompt, while both frozen teachers always read the original untagged prompt.

Training demonstrations come from an internal data pool that has no overlap with any evaluation set in chunks, source groups, texts, or questions. For offline evaluation, we return to single-chunk scoring on the three internal sets from \ifSubfilesClassLoaded{the RL section}{Section~\ref{sec:rl_data_construction}} and split them into a diagnostic split and a held-out split. We use the diagnostic split to compare candidate approaches. We use the held-out split to evaluate the final unified model against the two frozen teachers. All models use greedy decoding and the same frozen \dsvflash{} answer and \gptsixone{} judge models. Within each split, offline QA (0--100) weights every chunk equally rather than averaging equally across the three sets as in \ifSubfilesClassLoaded{the RL section}{Section~\ref{sec:rl_compression_dynamics}}. Stored length is reported as a percentage of the untagged Quality teacher on the same chunks.

\subsection{Two-Stage Model Unification}
\label{sec:unification_routes}

Appending a mode instruction to Quality Writer without further training barely changes output length on the diagnostic split. Prompting alone therefore cannot control output length.

For model unification, we adopt a two-stage approach. Directional Direct Preference Optimization (DPO)~\parencite{dpo_2023} first establishes a distinction between the Quality and Efficient mode prompts. Dual-teacher offline distillation then refines both writing behaviors in a single dense model. The resulting model switches modes solely through its system prompt and no longer needs either teacher at inference.

\subsection{Held-Out Results}
\label{sec:unification_method}

On the held-out split, the unified model keeps Quality QA close to the Quality teacher and surpasses the Efficient teacher on Efficient QA, with both modes within $2\%$ of their teachers' lengths. On this held-out split, switching from Quality to Efficient roughly halves total storage, and $98.0\%$ of chunks with valid outputs in both modes have a strictly shorter Efficient output.

\ifSubfilesClassLoaded{
  \printbibliography
}{}

\end{document}

\section{Limitations and Future Work}
\label{sec:limitations}

This report presents a dedicated writer, a data construction pipeline, a two-stage training methodology, and a controlled evaluation framework for structured long-term memory writing. Although the current models achieve competitive results on internal and public tasks, several boundaries remain regarding the writer's responsibilities, data coverage, evaluation scope, and deployment.

\paragraph{Writer scope and memory lifecycle.} The current writer follows an add-only output convention, generating new memories from recent history and the current turn. It does not directly read existing memories or perform deduplication, conflict resolution, version updates, or deletion. This scope keeps model training and evaluation focused on the quality of new writes, but a complete memory lifecycle still requires storage, retrieval, and management components above the writer. Investigating how the writer should coordinate with explicit update, conflict-resolution, and deletion interfaces would support more complex memory-state evolution while remaining compatible with the current structured writing protocol.

\paragraph{Data coverage and annotation quality.} The current data pipeline covers diverse conversational, document, and narrative materials, with automated validation and sampled audits controlling structural and semantic quality. Annotations may omit important conditions, misattribute facts, or incompletely represent changes of state. Sampled reviews cannot rule out these errors. Coverage of the current domains, material forms, and task instructions does not guarantee consistent effectiveness in unseen domains or under different writing protocols. Further data work should expand coverage of real interactions and low-resource scenarios, use difficult cases to refine annotation rules, and evaluate generalization across unseen domains, languages, and protocol changes.

\paragraph{Downstream components and scope of conclusions.} Fixing the retriever, answer model, and judge enables controlled comparisons between writers, but the resulting scores remain system-level measurements of writing, retrieval, answering, and judging rather than isolated measurements of writer-generated text. Differences between models may change when retrieval strategies, answer models, or scoring models are replaced. Accordingly, our conclusions apply most directly to the component configurations and evaluation protocols reported in this report. Robustness across diverse downstream configurations also requires further testing, complemented by fine-grained writing diagnostics and human evaluation to distinguish information omissions, retrieval failures, answer errors, and scoring biases.

\paragraph{Two-model deployment and future integration.} The Quality Writer and Efficient Writer provide quality-oriented and efficiency-oriented operating points, but two independent checkpoints require additional weight management and request routing in real services. The exploration in \ifSubfilesClassLoaded{the model unification chapter}{Section~\ref{sec:model_unification}} investigates mode switching within a single model as an additional direction. Future work will integrate the trained writers into the full MemoraX online system, adapting them to richer service configurations to further improve their capabilities and end-to-end performance, while evaluating their effectiveness, cost, stability, and suitability for different deployment requirements through the complete retrieval pipeline.

\ifSubfilesClassLoaded{
  \ifreportcitations
    \printbibliography
  \fi
}{}

\end{document}

\section{Conclusion}
\label{sec:conclusion}

In this work, we present \modelname{} for structured long-term memory writing. Together with \evaluationframeworkname{} and \benchmarkname{}, it forms an integrated approach spanning multi-route data construction, two-stage training, and controlled system evaluation. Full-parameter supervised fine-tuning first establishes structured writing in the \sftwritername{} checkpoint, after which two-phase GRPO training optimizes downstream QA utility under a relaxed length penalty to obtain Quality Writer and then continues from Quality Writer with a stronger length penalty to obtain Efficient Writer. Together, they provide distinct quality-oriented and efficiency-oriented operating points. On the evaluation side, the private benchmark supports model development and selection, while public evaluation covers eight benchmarks after model selection. Quality Writer scores 75.54 on \benchmarkname{} and achieves the highest score on six public benchmarks. Efficient Writer leads on Travel and Shop and, on the three internal fixed sets, reduces total serialized storage by 52.1\% with a 3.13-point decrease in offline QA. At the same time, we report task-specific metrics separately under a unified evaluation setup rather than combining heterogeneous results into a single aggregate score.

Beyond this two-model framework, the additional study in \ifSubfilesClassLoaded{the model unification chapter}{Section~\ref{sec:model_unification}} explores quality--efficiency switching in a single model through directional DPO and dual-teacher offline distillation, providing separate offline evidence for future deployment integration. The current work remains bounded by the writer's responsibilities, data coverage, annotation quality, and downstream component configurations, while managing and routing two models adds further serving complexity. Future work will therefore investigate coordination across the full memory lifecycle, generalization to broader domains and protocols, robustness under diverse downstream configurations, and quality--efficiency integration, with effectiveness and cost evaluated through the complete pipeline and real serving environments.

\ifSubfilesClassLoaded{
  \ifreportcitations
    \printbibliography
  \fi
}{}

\end{document}

\section*{Resource Availability}
\label{sec:resource_availability}
This report presents the technical methods and evaluation results for \modelname{}. The model weights, \harnessname{}, and related engineering components are not released with this report. Any future release of these resources will be announced through the MemoraX website, GitHub, and Hugging Face.

Interested users can start with the MemoraX online system, where our memory-writing models will also be made available in a future update. Before then, users may contact us to request free API usage credits for evaluating the models through an API server integrated with the \harnessname{} described in this report. Available models, credit amounts, usage periods, and rate limits will be confirmed with each user.

\section*{References}
\addcontentsline{toc}{section}{References}
\printbibliography[heading=none]

\clearpage
\appendix
\phantomsection
\addcontentsline{toc}{section}{Appendix}
\begin{center}
  {\sffamily\fontsize{15.2}{18.2}\selectfont\bfseries\color{MemoraXInk}Appendix\par}
\end{center}
\vspace{0.5em}

\section{Memory Record Examples}
\label{app:memory_examples}

This appendix presents two illustrative memory-writing examples created for this report. For clarity, each example shows only one memory and its direct evidence message; a complete writing example may contain additional memories. The full system prompt is omitted.

\subsection{Task-Oriented Request}

\begin{tcolorbox}[
  enhanced,
  breakable,
  title={Direct Evidence and Extracted Memory},
  colback=MemoraXWash,
  colbacktitle=MemoraXBlue,
  colframe=MemoraXBlue,
  coltitle=white,
  fonttitle=\sffamily\bfseries\small,
  fontupper=\small,
  boxrule=0.45pt,
  arc=1.2mm,
  left=3.6mm,
  right=3.6mm,
  top=2.8mm,
  bottom=2.8mm,
  before skip=2.5mm,
  after skip=2.8mm
]
\textbf{Direct evidence (\texttt{m1}, user).}\par
Please remind me to send the revised project timeline to the design team at 9:30 AM on June 18, 2026.

\medskip
\textbf{Extracted memory.}\par
\smallskip
\begin{tabularx}{\linewidth}{lX}
  \toprule
  \textbf{Field} & \textbf{Value} \\
  \midrule
  \texttt{bucket\_type} & \texttt{evidence} \\
  \texttt{subject\_key} & \texttt{task:project\_timeline\_reminder} \\
  \texttt{predicate\_key} & \texttt{task.goal} \\
  \texttt{text} & The user requested a reminder to send the revised project timeline to the design team at 9:30 AM on June 18, 2026. \\
  \texttt{source\_ids} & \texttt{["m1"]} \\
  \bottomrule
\end{tabularx}
\end{tcolorbox}

\subsection{Event in a Roleplay}

\begin{tcolorbox}[
  enhanced,
  breakable,
  title={Direct Evidence and Extracted Memory},
  colback=MemoraXWash,
  colbacktitle=MemoraXBlue,
  colframe=MemoraXBlue,
  coltitle=white,
  fonttitle=\sffamily\bfseries\small,
  fontupper=\small,
  boxrule=0.45pt,
  arc=1.2mm,
  left=3.6mm,
  right=3.6mm,
  top=2.8mm,
  bottom=2.8mm,
  before skip=2.5mm,
  after skip=2.8mm
]
\textbf{Direct evidence (\texttt{m7}, user).}\par
\emph{Mira points to a lantern beyond the stone bridge.} ``Please stay with me until we reach the inn,'' she says to Rowan.

\medskip
\textbf{Extracted memory.}\par
\smallskip
\begin{tabularx}{\linewidth}{lX}
  \toprule
  \textbf{Field} & \textbf{Value} \\
  \midrule
  \texttt{bucket\_type} & \texttt{timeline} \\
  \texttt{subject\_key} & \texttt{mira} \\
  \texttt{predicate\_key} & \texttt{roleplay.escort\_request} \\
  \texttt{text} & In the roleplay, Mira asks Rowan to stay with her until they reach the inn. \\
  \texttt{source\_ids} & \texttt{["m7"]} \\
  \bottomrule
\end{tabularx}
\end{tcolorbox}

\ifSubfilesClassLoaded{
  \ifreportcitations
    \printbibliography
  \fi
}{}

\end{document}

\section{Data and Evaluation Documentation}
\label{app:documentation}

\subsection{Public Dataset Testing Specification}
\label{app:public_specs}

Table~\ref{tab:public_testing_spec} summarizes the fixed evaluation scope, dataset size, and question composition for each public benchmark reported in Section~\ref{sec:eval_public}.

\begin{table}[H]
  \centering
  \caption{Testing specification for public benchmarks.}
  \label{tab:public_testing_spec}
  \begin{tabularx}{\linewidth}{@{}l>{\raggedright\arraybackslash}p{0.31\linewidth}>{\raggedright\arraybackslash}X@{}}
    \toprule
    \textbf{Dataset} & \textbf{Fixed evaluation scope} & \textbf{Size and composition} \\
    \midrule
    LoCoMo Original & All 10 conversations and all questions & 1,986 questions; 282, 321, 96, 841, and 446 for Categories 1--5 \\
    LoCoMo-Refined & All questions in the full public release & 1,382 questions; Categories 1--4: 213, 299, 68, and 802 \\
    PersonaMem-32K & All questions in the 32K split & 589 questions; 37 shared contexts; 222 official context prefixes; 7 types \\
    PersonaMem-v2-32K & All questions in the 32K version & 5,000 questions; 200 32K conversation histories \\
    ScriptMem & All questions across the four scripts & 457 questions: 298 single-choice, 123 multi-select, and 36 ordering \\
    BEAM-1M & Full 1M split of BEAM & 35 conversations; 700 questions; 70 per capability across 10 capabilities \\
    Travel & Full Group Travel Planning set in MemoryArena & 270 tasks, 5--9 subtasks per task \\
    Shop & Full Bundled Web Shopping set in MemoryArena & 150 tasks, 6 subtasks per task \\
    \bottomrule
  \end{tabularx}
\end{table}

\section{Authors}
\label{app:w1-authors}

\noindent\textbf{Project Leads}\\
Heng~You, Jinyi~Liu

\medskip
\noindent\textbf{Core Contributors}\\
Haoran~Li, Yuanliang~Zhu, Hao~Wei, Xiaoyong~Chen, Qiyu~Wu, Honglin~Cao

\medskip
\noindent\textbf{Supervision}\\
Dong~Li, Yan~Zheng, Jianye~Hao

\end{document}